\documentclass[letterpaper, 10 pt, conference]{ieeeconf}  
\usepackage{graphicx}
\usepackage{mathtools}
\usepackage{cleveref}
\usepackage{amsmath}
\usepackage{cite}

\IEEEoverridecommandlockouts                              

\title{\LARGE \bf
Many-Legged Morphology Enables Dynamic Robotic Climbing}

\author{Massimiliano Iaschi$^{1}$, Jianfeng Lin$^{2}$, Juntao He$^{1}$, Tianyu Wang$^{1}$,\\
Aleksandar Boskovic$^{3}$, Lorenzo Dolfi$^{1}$, Tony G. Chen$^{1,4}$, Daniel I. Goldman$^{1,5}$
\thanks{$^{1}$Institute for Robotics and Intelligent Machines (IRIM), Georgia Institute of Technology, Atlanta, GA 30332, USA.}
\thanks{$^{2}$Quantitative Biosciences, Georgia Institute of Technology, Atlanta, GA 30332, USA.}
\thanks{$^{3}$Department of Mechanical Engineering, Harvard University, Cambridge, MA 02138, USA.}
\thanks{$^{4}$George W. Woodruff School of Mechanical Engineering, Georgia Institute of Technology, Atlanta, GA 30332, USA.}
\thanks{$^{5}$School of Physics, Georgia Institute of Technology, Atlanta, GA 30332, USA.}
\thanks{This work has been submitted to the IEEE for possible publication. Copyright may be transferred without notice, after which this version may no longer be accessible.}
}

\begin{document}
\raggedbottom

\maketitle
\thispagestyle{empty}
\pagestyle{empty}

\begin{abstract}
A wide variety of climbing robots have been developed for locomotion across different surfaces. Despite substantial progress, at the kilogram scale, combining terrestrial versatility with simplicity in mechanics and control remains challenging. Moreover, most existing platforms rely on relatively few supporting limbs, making local attachment loss potentially destabilizing and often motivating conservative quasi-static locomotion. Inspired by the performance of elongate many-legged robots on complex terrestrial terrains, we hypothesize that their elongated, low-profile geometry and spatially distributed contacts can provide a different route to robust climbing while preserving simple and rapid locomotion. We test this hypothesis using a kilogram-scale centipede-inspired robot with up to twelve single-degree-of-freedom rotary limbs equipped with passive microspine interfaces. Experiments systematically varying segment number from three ($0.5$~m long) to six segments ($1$~m long), together with surface inclination from $50^\circ$ to $80^\circ$, reveal that longer morphologies extend the climbing range, enable robust horizontal-to-steep transitions, and facilitate self-recovery following substantial attachment loss, while simple changes in contact timing further extend the climbing limit. Finally, vertical experiments at $90^\circ$ reveal sustained ascent at approximately $0.2$~m/s even with gaits that periodically pass through configurations unable to support the robot statically.
\end{abstract}

\section{INTRODUCTION}

\begin{figure}[t]
    \centering
    \includegraphics[width=\linewidth]{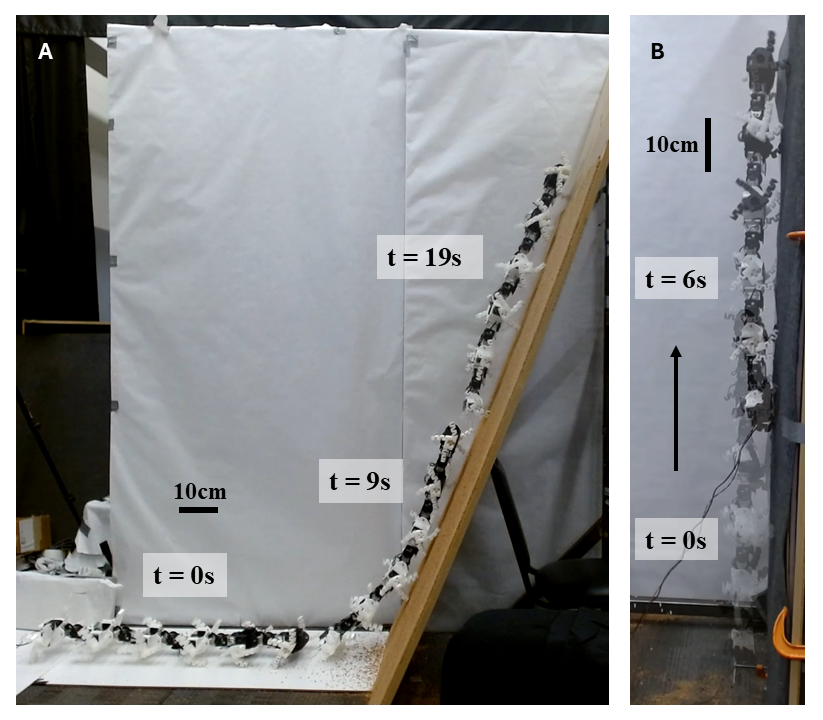}
    \caption{\textbf{Many-legged robot performing multimodal locomotion across horizontal, inclined, and vertical surfaces.} (A) Overlaid snapshots of the six-segment robot transitioning from horizontal terrain onto a $75^\circ$ corkboard incline and subsequently ascending to the top. (B) Overlaid snapshots of the robot climbing vertically on a felt-covered surface.}
    \label{fig:concept}
\end{figure}%

Climbing robots extend the operational workspace of mobile robots to vertical and inverted environments relevant to inspection, maintenance, and exploration~\cite{schmidt2013survey}. Legged climbers have employed adhesion mechanisms including pneumatic suction, magnetic and electroadhesive interfaces, and bio-inspired mechanical attachments, each suited to different applications and environments~\cite{schmidt2013survey,shi2022suction,guo2020electroadhesion,hong2022marvel,kim2008stickybot,asbeck2006spinybot}. Despite substantial progress, existing platforms do not generally combine rapid locomotion at kilogram scale, robustness to local attachment failure, versatility across terrestrial and climbing environments, and simplicity in both mechanics and control.

\begin{figure*}[t]
    \centering
    \includegraphics[width=\textwidth]{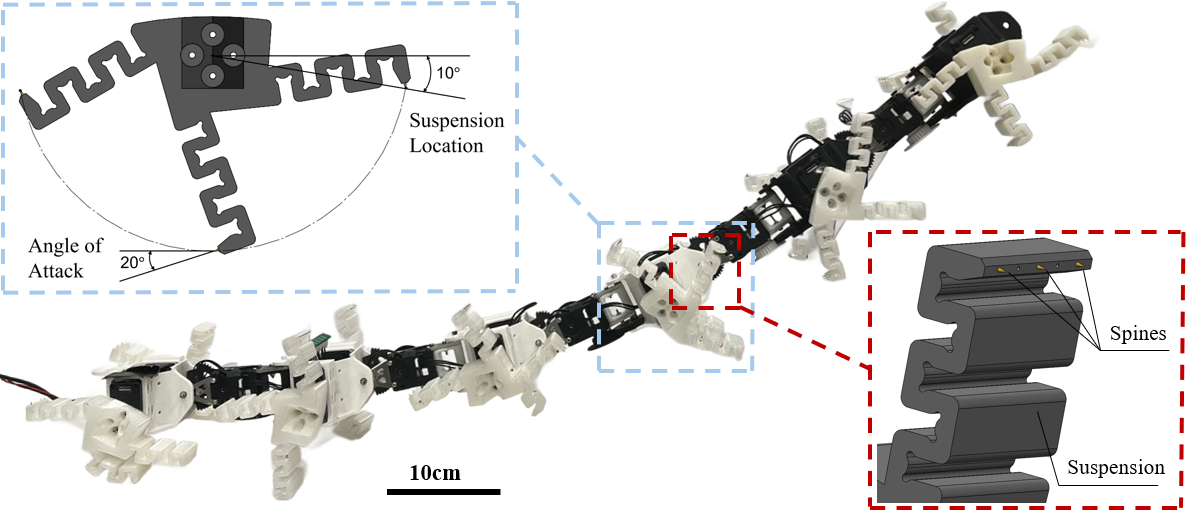}
    \caption{\textbf{Design of the many-legged climbing robot and compliant microspine limb.} Center: photograph of the modular robot, comprising articulated body segments with continuously rotating limbs equipped with passive microspine interfaces. Left: geometry of an individual climbing limb, showing the $20^\circ$ spine angle of attack and the  $10^\circ$ orientation of the compliant suspension relative to the horizontal diameter. Right: CAD detail of the compliant suspension and microspine arrangement used for surface engagement.}
    \label{fig:design}
\end{figure*}

Pneumatic adhesion can generate large attachment forces, but requires additional vacuum hardware and energy, while pressure dynamics can limit rapid locomotion \cite{shi2022suction,yuan2024negativepressure}. Electroadhesion is lightweight and controllable, but its relatively low holding pressure and high actuation voltage can complicate integration into compact legged systems \cite{derivaz2018hamre,guo2020electroadhesion}. Magnetic adhesion can support large loads and enable highly capable climbing platforms \cite{bandyopadhyay2018magneto,hong2022marvel}. However, it is inherently restricted to ferromagnetic surfaces and often relies on substantial climbing-specific hardware and control complexity.

In contrast to these active attachment mechanisms, bio-inspired approaches can exploit passive surface interactions for climbing. Gecko-inspired dry adhesives provide strong, low-power attachment, but are generally most effective on smooth, clean surfaces, limiting their versatility \cite{kim2008stickybot,henrey2014abigaille}. Microspines and claws have enabled climbing across a
much wider range of surfaces and morphologies
\cite{asbeck2006spinybot,spenko2008rise,parness2017lemur,nadan2024loris}.
Kilogram-scale systems such as RiSE, LEMUR, and LORIS use relatively few,
highly actuated limbs and carefully coordinate attachment, loading, and
detachment, favoring secure but comparatively conservative locomotion with
limited redundancy following local attachment loss
\cite{spenko2008rise,parness2017lemur,nadan2024loris}. DynoClimber demonstrates
that kilogram-scale climbing can instead be highly dynamic, reaching
approximately $0.67$~m/s at 2.6~kg, but relies on a specialized two-legged
morphology dedicated to vertical climbing, limiting both terrestrial
versatility and redundancy to attachment loss
\cite{lynch2012dynoclimber}.
Continuous rotary microspine systems offer another route toward simpler and
faster climbing. Robots such as DROP and Tbot achieve rapid climbing and
horizontal-to-vertical transitions with relatively simple mechanical and
control architectures, but have masses roughly one to two orders of magnitude lower than those of the microspine systems discussed above~\cite{carpenter2016rotary,liu2015tbot}. At 2.5~kg, T-RHex provides a
particularly relevant precedent by integrating microspine climbing with an
existing rotary-limbed terrestrial robot. Although the platform
preserves its terrestrial locomotion architecture, reported climbing was
limited to approximately $55^\circ$ and remained substantially slower than
terrestrial running \cite{martone2019trhex}. 

Thus, prior systems realize
different subsets of scale, speed, mechanical and control simplicity,
terrestrial versatility, and robustness, but combining these capabilities in
a single climbing platform remains challenging.

Elongated many-legged robots offer a fundamentally different morphological approach. In terrestrial settings, these systems distribute numerous limbs along serially repeated body segments, providing spatial redundancy that enables continued movement despite missing or degraded footholds under relatively simple control \cite{chong2023matter,iaschi2025peristaltic,he2025tactile}. We propose that this redundancy becomes particularly valuable on steep surfaces, where the loss of only a few supporting limbs can rapidly destabilize a robot with fewer available footholds.

More specifically, elongated many-legged morphology may offer four complementary advantages for climbing. First, longitudinal modular scaling increases robot size by adding repeated legged segments, allowing the number of potential contacts to grow approximately linearly with mass rather than through the cubic mass increase associated with isotropic scaling. Second, the resulting low-profile geometry keeps the center of mass close to the surface, reducing the gravitational moment tending to rotate the robot away from the wall. Third, the extended body provides a large longitudinal support span, potentially allowing posterior limbs to continue supporting and propelling the robot while anterior limbs engage the next surface during transitions. Finally, the large number of distributed footholds introduces redundancy: following local contact loss, other limbs may arrest downward motion while new engagements are established, enabling self-recovery rather than immediate catastrophic detachment. We therefore hypothesize that increasing segment number, and consequently both robot length and the number of available footholds, can extend the achievable inclination range while improving transition capability and robustness to local failure.

We investigate these principles using a kilogram-scale many-legged robot with up to twelve single-degree-of-freedom rotary limbs. Climbing is introduced through a passive modification of the terrestrial limb design by the addition of compliance and microspines, without active attachment mechanisms or additional limb degrees of freedom, while retaining the same low-dimensional open-loop locomotion architecture. This parallels biological climbers such as cockroaches, which display similar gait kinematics between level and vertical locomotion while redistributing leg forces \cite{goldman2006cockroach}. We systematically vary segment number and surface inclination to characterize ascent, horizontal-to-steep transitions, and recovery following attachment loss, and subsequently modify gait timing to examine how contact coordination influences the climbing limit. Longer morphologies negotiate progressively steeper surfaces, perform robust transitions, and recover from substantial attachment loss, while simple gait modulation further extends the achievable range. Finally, vertical experiments demonstrate sustained ascent at approximately $0.2$~m/s or $0.2$~BL/s even with gaits that periodically pass through configurations unable to support the robot statically (Fig.~\ref{fig:concept}).

\section{ROBOT DESIGN AND CONTROL}

\subsection{Robot Design}

Building on design principles from previously developed centipede-like terrestrial robots, including elongated modular morphologies and traveling-wave coordination across many limbs \cite{chong2022general,chong2023matter}, we use a modular many-legged robot composed of serially connected body segments (Fig.~\ref{fig:design}). Adjacent segments are connected through actuated yaw and pitch joints, providing two backbone degrees of freedom per inter-segment connection. In the full six-segment configuration used in this work, the robot has a total mass of approximately 3~kg and measures 1~m in length.

In its original configuration (before the addition of the climbing interface), each segment carries a pair of independently actuated single-degree-of-freedom eccentric rotary limbs. Related elongated many-legged terrestrial robots have recently employed C-shaped or O-shaped rotary limbs as a simple means of generating distributed ground contacts \cite{chong2025robust}. Continuous rotation of these limbs mechanically generates alternating stance and aerial phases, providing the time-varying make--break contact characteristic of legged terrestrial locomotion while retaining simple rotary actuation \cite{saranli2001rhex,chong2023slipping}.

A central objective of this work is to investigate whether this elongated, many-legged terrestrial architecture can provide a foundation for rapid climbing, multimodal locomotion, and recovery from attachment loss without substantial changes to the original configuration or additional complexity in hardware and control. Accordingly, we retain the modular body, continuously rotating single-degree-of-freedom limbs, and low-dimensional open-loop locomotion strategy, while introducing climbing capability primarily through a passive modification of the limb--surface interface. 

Throughout the climbing experiments, the backbone yaw and pitch joints are commanded to zero position with actuator torque enabled, such that the body remains nominally straight. Some passive deformation, however, is accommodated through structural and joint compliance arising from gear backlash, finite actuator stiffness under the nominal PID gains, and small mechanical clearances, particularly during transitions between surfaces, without requiring active body-shape control.

\subsection{Climbing Limb Design}

To preserve mechanical and control simplicity, we use passive microspines, which engage the surface through asperity interlocking or penetration, depending on the substrate, and are  compatible with continuous rotary limb actuation. Rotary microspine systems such as DROP and Tbot have previously demonstrated rapid climbing and horizontal-to-vertical transitions with relatively simple architectures~\cite{carpenter2016rotary,liu2015tbot}. Here, we extend this approach to a kilogram-scale many-legged robot using a lightweight, entirely passive interface replicated across all limbs.

Directly adding microspine suspensions to the original eccentric limb profile, however, proved unsuitable for climbing because the different spine groups occupied substantially different radial distances from the rotation axis. At a given body--surface separation, only spine groups at sufficiently large radii could reliably reach the surface, resulting in brief and nonuniform engagement. We therefore repositioned the spine contacts along a semicircular envelope concentric with the rotation axis. This preserves the essential stance--aerial structure of the terrestrial limb, with approximately one half-revolution of surface interaction and one half-revolution out of contact, while maintaining a nearly constant contact radius and providing a more uniform opportunity for engagement throughout the stance portion of the cycle.  

The final climbing limb incorporates three compliant microspine suspensions distributed along the semicircular contact region (Fig.~\ref{fig:design}). Each suspension carries three spine tips, yielding nine potential microspine contacts per limb. The suspensions are monolithically fabricated from TPU 95A as serpentine flexures (effective stiffness $\approx 0.24~\mathrm{N/mm}$), allowing the three spine groups to deflect independently, prolong surface engagement, and redistribute load while remaining entirely passive. TiN-coated Organ Needle HAx130N PD sewing needles are used as the spine tips and are secured within the printed suspensions using Loctite 401.  The primary design parameters are the nominal spine angle of attack $\alpha$, defined relative to the local tangent of the semicircular envelope, the angular placement and number of compliant suspensions, suspension stiffness, the number of spines per suspension, and spine protrusion length. In the final design, $\alpha=20^\circ$, with the compliant suspensions oriented at $10^\circ$ relative to the horizontal axis of the limb. These parameters were refined through iterative experiments, but a systematic characterization of spine--surface interactions and suspension mechanics remains for future work.

\begin{figure*}[t]
    \centering
    \includegraphics[width=\linewidth]{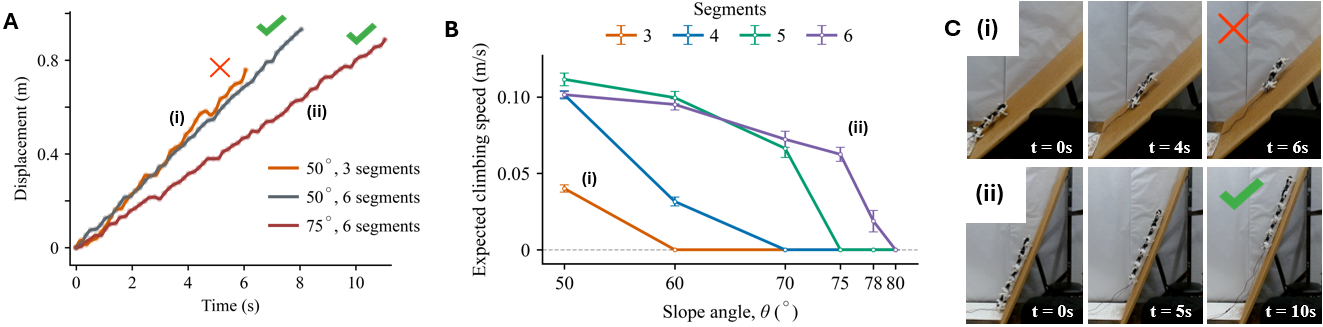}
    \caption{\textbf{Climbing performance as a function of segment number and slope angle.}
    (A) Representative displacement trajectories for an unsuccessful three-segment trial at $\theta=50^\circ$ and successful six-segment trials at $\theta=50^\circ$ and $75^\circ$.
    (B) Expected climbing speed as a function of slope angle, $\theta$, for robots composed of three, four, five, and six segments, computed as the mean speed of successful trials multiplied by the corresponding success rate across five trials per condition. Error bars indicate $\pm1$ sample standard deviation of the successful-trial speeds, scaled by the success rate. Increasing segment number extends sustained locomotion to progressively steeper slopes, with the six-segment robot remaining successful in three of five trials at $78^\circ$.
    (C) Representative image sequences corresponding to the conditions highlighted in (A--B): (i) an unsuccessful three-segment trial at $\theta=50^\circ$, and (ii) a successful six-segment trial at $\theta=75^\circ$.}
    \label{fig:speed}
\end{figure*}%
\subsection{Gait Control Template}

The climbing gait is generated by prescribing a traveling phase wave across the continuously rotating limbs. Let $N$ denote the number of leg pairs and $n=N-1$ the number of intervals between consecutive ipsilateral legs. The global gait phase is
\begin{equation}
    \phi_c(t)=\frac{2\pi t}{T},
\end{equation}
where $T$ is the gait period. Following the phase-based formulation for multi-legged locomotion in~\cite{chong2022general}, the phases of the left and right limbs of module $i\in\{1,\ldots,N\}$ are prescribed as
\begin{equation}
\begin{aligned}
\phi_{i,L}(t)
&=
\phi_c(t)+2\pi(i-1)\Phi_{\mathrm{lat}},\\
\phi_{i,R}(t)
&=
\phi_{i,L}(t)+\pi,
\end{aligned}
\label{eq:leg_phase_control}
\end{equation}
where $\Phi_{\mathrm{lat}}$ is the phase lag between consecutive ipsilateral limbs. The contralateral phase offset is therefore fixed at $\pi$. We parameterize the ipsilateral traveling wave by the spatial frequency $\xi$ according to
\begin{equation}
    \Phi_{\mathrm{lat}}=-\frac{\xi}{n}.
\label{eq:spatial_frequency}
\end{equation}
Thus, $\xi=1$ produces one complete phase wave from the anterior to the posterior limb pair.

Each limb phase is mapped to a commanded rotation angle using a
Buehler clock~\cite{saranli2001rhex}. Defining
$\psi=\mathrm{mod}(\phi,2\pi)$,
\begin{equation}
B(\psi)=\phi_{\min}+
\begin{cases}
k_s\psi,
& \psi<2\pi D_s,\\[2pt]
\Delta\phi_s+k_f(\psi-2\pi D_s),
& \psi\geq2\pi D_s,
\end{cases}
\label{eq:buehler_clock}
\end{equation}
with
\begin{equation}
k_s=\frac{\Delta\phi_s}{2\pi D_s},
\qquad
k_f=\frac{2\pi-\Delta\phi_s}{2\pi(1-D_s)}.
\label{eq:buehler_slopes}
\end{equation}
The resulting commanded angle is understood modulo $2\pi$. Here,
$D_s$ specifies the fraction of the gait cycle spent in slow rotation,
$\Delta\phi_s$ the corresponding angular excursion, and $\phi_{\min}$
the angular location at which the slow interval begins
(Fig.~\ref{fig:control}A). The complementary portion of the cycle is
traversed at a higher angular velocity so that one complete limb
rotation is still executed every period $T$. Consequently, the
Buehler clock redistributes time within the limb cycle without changing
the inter-limb phase relationships or gait period. Shifting
$\phi_{\min}$ changes where the leg dwells: placing the slow interval
near the surface-facing portion of the rotation increases the time
available for attachment and the number of simultaneous contacts,
whereas shifting it away from the surface reduces contact. Uniform
rotation is recovered when $\Delta\phi_s=2\pi D_s$, for which
$k_s=k_f=1$.

\begin{figure}[!t]
    \centering
    \includegraphics[width=\linewidth]{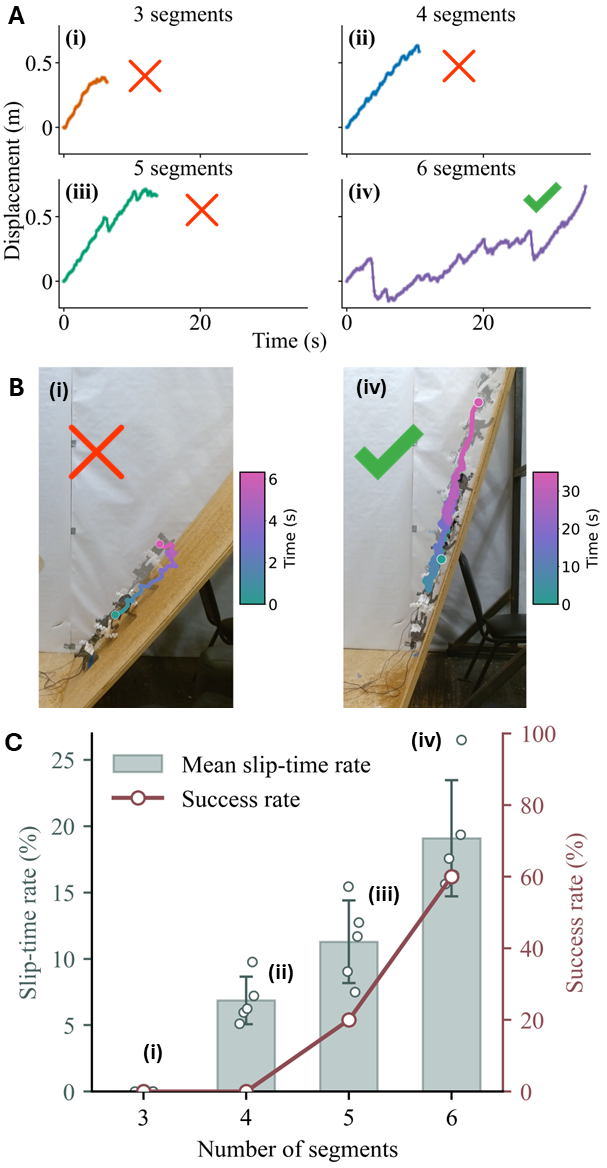}
    \caption{\textbf{Increasing segment number enables self-recovery from transient slipping during climbing.} 
    (A) Representative displacement trajectories for robots tested at their respective near-limit inclinations: (i) three segments at $55^\circ$, (ii) four segments at $65^\circ$, (iii) five segments at $73^\circ$, and (iv) six segments at $78^\circ$. Shorter robots fail after losing contact, whereas longer robots can undergo repeated backward slipping events and subsequently recover forward motion. 
    (B) Time-colored trajectories for representative (i) three-segment and (iv) six-segment trials, illustrating failure following loss of contact in the shorter robot and repeated slipping and recovery with overall upward progression in the longer robot. 
    (C) Mean slip-time rate and climbing success rate as a function of the number of robot segments. Individual markers show the slip-time rate measured in each trial, while bars indicate the mean and error bars indicate $\pm1$ sample standard deviation based on five trials per data point.}
    \label{fig:recovery}
\end{figure}

\section{RESULTS}

\subsection{Climbing Speed Across Morphology and Slope}

To quantify how robot morphology and surface inclination affect climbing performance, we first tested configurations comprising three to six body segments on a wooden ramp covered with a 6-mm-thick cork substrate, while independently varying the slope. Five trials were performed for each combination of segment number and slope angle. Across all experiments, the gait parameters were held fixed: the spatial frequency was set to $\xi=1$, corresponding to one spatial wave along the ipsilateral limbs, the gait period was $T=2$~s ($0.5$~Hz), and contralateral limbs were maintained $\pi$ out of phase. Limb rotation was commanded at constant angular speed, without Buehler-clock modulation. These parameters were selected empirically prior to the experiments and were retained throughout the subsequent experiments unless explicitly stated otherwise.

A trial was classified as unsuccessful if the robot pitched backward or contacted either lateral boundary of the climbing surface. For each successful trial, climbing speed was computed over the interval beginning when all limbs had entered the inclined surface and ending when the leading limb reached the upper end of the corkboard. For each condition, expected climbing speed was then computed as the mean speed of successful trials multiplied by the corresponding success rate across the five trials, thereby combining climbing speed and reliability in a single metric.

The resulting performance exhibits a strong dependence on segment number as the slope increases (Fig.~\ref{fig:speed}B). At $50^\circ$, the three-segment configuration failed in three of five trials, whereas the six-segment robot completed all trials up to $75^\circ$ and remained successful in three of five trials at $78^\circ$. Representative trajectories and image sequences illustrate these contrasting outcomes in Fig.~\ref{fig:speed}A,C. Interestingly, increasing segment number did not consistently increase expected climbing speed at lower inclinations: at $50^\circ$, the five-segment configuration achieved the highest expected climbing speed, while the four- and six-segment robots exhibited comparable expected speeds. In contrast, as the incline increased, the six-segment morphology maintained successful climbing at angles for which the shorter configurations failed in all trials.

\begin{figure*}[t]
    \centering
    \includegraphics[width=\textwidth]{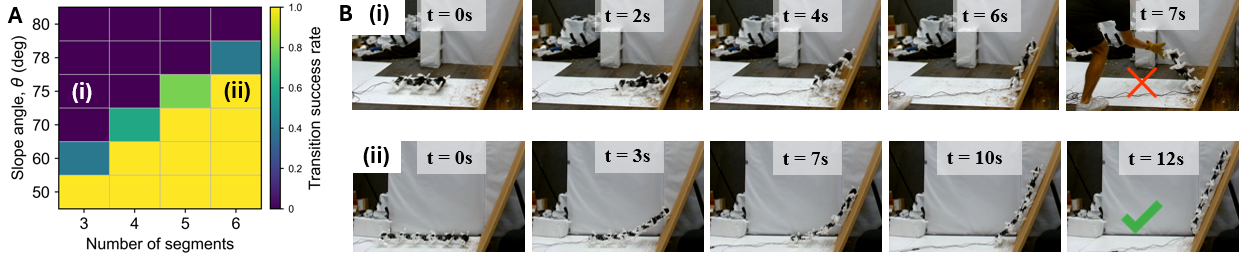}
    \caption{\textbf{Increasing segment number extends horizontal-to-steep transition capability.} (A) Transition success rate as a function of slope angle, $\theta$, and number of robot segments based on five trials per condition. Longer robots successfully transition onto progressively steeper surfaces up to about $78^\circ$, while shorter robots fail as slope angle increases. (B) Representative image sequences for the conditions highlighted in (A): (i) an unsuccessful transition by a three-segment robot at $\theta=75^\circ$, resulting in loss of contact and catastrophic failure, and (ii) a successful transition by a six-segment robot at the same slope angle, in which the elongated body spans the horizontal and inclined surfaces until contact of all limbs on the incline is established.}
    \label{fig:transition}
\end{figure*}

\subsection{Self-Recovery from Transient Slipping}

To examine the ability of different morphologies to recover from transient attachment loss, each robot length was tested near its empirically determined climbing limit. For each morphology, the ramp inclination was progressively increased until upward locomotion could no longer be obtained and trials were dominated by continuous detachment. The inclination was then reduced to the greatest near-limit condition at which upward progression remained possible but attachment failures occurred frequently. This procedure resulted in test inclinations of $55^\circ$, $65^\circ$, $73^\circ$, and $78^\circ$ for the three, four, five, and six-segment configurations, respectively. These morphology-specific inclinations intentionally place each robot close to the boundary of successful climbing, allowing the response to transient contact loss to be compared across robot lengths.

The resulting displacement trajectories reveal a qualitative change in failure dynamics as the number of segments increases (Fig.~\ref{fig:recovery}A). The three-segment robot exhibits relatively smooth upward motion until failure, which is often catastrophic and characterized by pitching back, with no evidence of recoverable backward displacement. With four segments, small intermittent losses of height begin to appear throughout the trajectory, corresponding to short slip events followed by renewed upward progression. These events become substantially larger for the five-segment robot, which can lose approximately $0.1$~m of height before re-establishing upward motion. The six-segment morphology exhibits the most pronounced intermittent dynamics: large downward excursions, including an initial loss of approximately $0.4$~m, are repeatedly followed by renewed ascent. We define this behavior as self-recovery: the robot regains net upward locomotion following a transient downward slip without external intervention, explicit failure detection, or replanning. Representative spatial trajectories emphasize the contrast between catastrophic failure of the three-segment robot and recovery of the six-segment robot (Fig.~\ref{fig:recovery}B).

Quantifying these dynamics through the slip-time rate, defined as the percentage of trial time spent undergoing downward motion, shows that the amount of slipping increases systematically with robot length (Fig.~\ref{fig:recovery}C). Importantly, this increase is accompanied by an increase in climbing success rather than a deterioration in performance. The result should not be interpreted as slipping itself being advantageous. In contrast to locomotion regimes in which slipping can directly contribute to propulsion \cite{chong2023slipping}, the downward slips observed here represent temporary losses of attachment and therefore constitute undesirable events. Their significance is instead that longer morphologies can survive such events: rather than progressing directly from attachment loss to catastrophic failure, the robot can remain sufficiently engaged with the surface to establish new microspine contacts and resume ascent. Even when recovery is unsuccessful, the resulting failure is typically less severe than in shorter morphologies, with the robot remaining partially supported by the surface rather than immediately undergoing complete detachment. Thus, near the climbing limit, robustness is governed not only by the ability to avoid contact failure, but also by the ability to recover after failure has already begun.

\subsection{Horizontal-to-Steep Surface Transitions}

To evaluate horizontal-to-incline transitions, we performed five trials for each combination of segment number and slope angle. A trial was considered successful only if all limbs transferred onto the corkboard and the robot reached a fully supported, approximately aligned configuration; trials in which the leading body detached or began to fall were classified as failures. The resulting capability map (Fig.~\ref{fig:transition}A) is largely binary, with reliable success and failure regions separated by a narrow morphology--slope boundary. Increasing segment number shifts this boundary toward steeper inclinations, as illustrated by the representative failure and success sequences in Fig.~\ref{fig:transition}B(i--ii). Longer robots also exhibit visible gravity-induced bending as the body spans the horizontal and inclined surfaces, allowing additional limbs to remain in contact with both surfaces compared with the geometry of a perfectly rigid body spanning the corner.

\subsection{Extending the Climbing Limit Through Gait Control}

\begin{figure}[!ht]
    \centering
    \includegraphics[width=\linewidth]{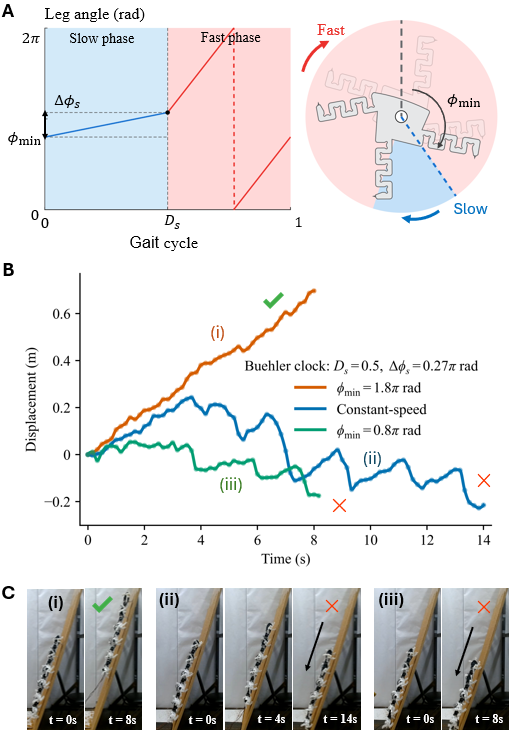}
    \caption{\textbf{Buehler-clock control extends the climbing limit on steep slopes.}
    (A) Buehler-clock mapping between gait phase and commanded limb angle, shown for the high-contact gait. The slow interval is defined by $D_s$ and $\Delta\phi_s$, while $\phi_{\min}$ determines its angular location. The low-contact gait retains the same $D_s$ and $\Delta\phi_s$ but shifts the slow interval through $\phi_{\min}$.
    (B) Representative displacement trajectories at $\theta=80^\circ$ for the low-contact Buehler gait ($\phi_{\min}=1.8\pi~\mathrm{rad}$), constant-speed rotation, and the high-contact Buehler gait ($\phi_{\min}=0.8\pi~\mathrm{rad}$), with $D_s=0.5$ and $\Delta\phi_s=0.27\pi~\mathrm{rad}$ for both Buehler conditions. Only the low-contact gait achieves successful ascent.
    (C) Representative snapshots of (i) successful low-contact climbing, (ii) failure under constant-speed rotation, and (iii) failure with the high-contact gait.}
    \label{fig:control}
\end{figure}

Having established the climbing capabilities provided by morphology, we next tested whether gait parameters could further extend the operating limit while fixing the morphology to the six-segment configuration. Three control conditions were evaluated over ten trials each at approximately $80^\circ$, an inclination at which constant-speed rotation no longer produced successful ascent. In addition to constant-speed control, we tested two Buehler-clock configurations with $D_s=0.5$ and $\Delta\phi_s=0.27\pi~\mathrm{rad}$ held fixed, while varying the angular location of the slow interval between $\phi_{\min}=1.8\pi~\mathrm{rad}$ and $\phi_{\min}=0.8\pi~\mathrm{rad}$ (Fig.~\ref{fig:control}A). These conditions produce substantially different contact patterns: the $\phi_{\min}=1.8\pi~\mathrm{rad}$ gait is a lower-contact gait with approximately six limbs in the nominal contact portion of the cycle on average and higher limb velocity during surface interaction; constant-speed rotation produces approximately eight simultaneous nominal contacts; and the $\phi_{\min}=0.8\pi~\mathrm{rad}$ gait is slower and more contact-rich, with approximately ten limbs in the nominal contact portion of the cycle on average.

Representative displacement trajectories and corresponding image sequences are shown in Fig.~\ref{fig:control}B--C. The faster, lower-contact $\phi_{\min}=1.8\pi~\mathrm{rad}$ gait produced sustained ascent in $5/10$ trials [Fig.~\ref{fig:control}B and C(i)], whereas both constant-speed control and the slower, more contact-rich $\phi_{\min}=0.8\pi~\mathrm{rad}$ gait failed in all 10 trials [Fig.~\ref{fig:control}B and C(ii--iii)]. Thus, surprisingly, fewer, more dynamically timed contacts can outperform configurations with a greater number of simultaneous contacts.

\subsection{Dynamic $90^\circ$ Climbing Despite Static Instability}

Finally, we evaluated $90^\circ$ climbing. A felt-covered surface was selected as a practical test substrate because it provided reliable microspine engagement while still allowing consistent disengagement during continuous limb rotation. With constant-speed limb rotation, the robot achieved repeated successful vertical ascents, as shown in the supplementary video.

\begin{figure}
    \centering
    \includegraphics[width=\linewidth]{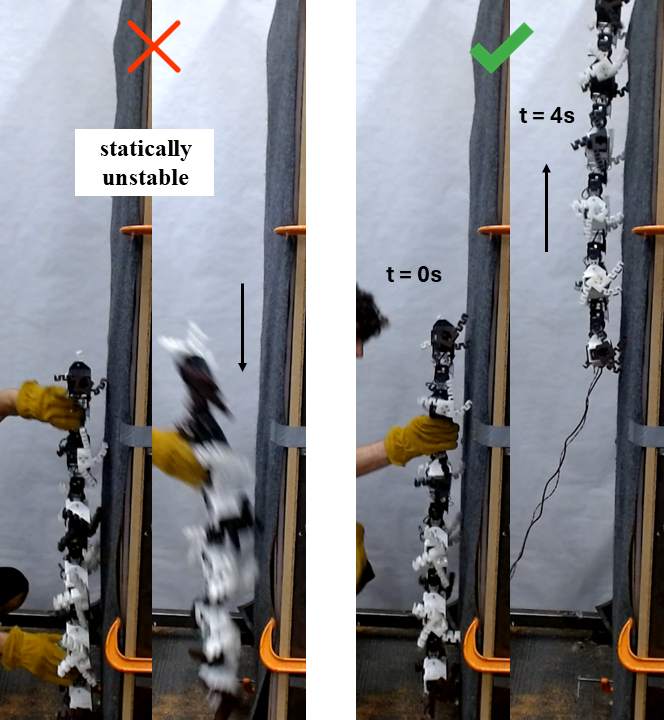}
    \caption{\textbf{Phase-dependent loss of static stability reveals a dynamic robotic climbing regime.} Left: when released without limb actuation from a statically unstable phase of the gait, the robot detaches and falls. Right: continuous cyclic actuation of the same gait sustains attachment and enables vertical ascent at approximately $0.2$~m/s.}
    \label{fig:dynamic}
\end{figure}

A more striking behavior emerged with the low-contact Buehler-clock gait. On the felt-covered vertical surface, this gait periodically passed through configurations with too few simultaneous contacts to statically support the robot. At one such configuration, the robot was positioned against the wall and released without actuation; it immediately detached and fell (Fig.~\ref{fig:dynamic}, left), with the same behavior observed from several other initial phases. Continuous actuation of the same gait, however, produced sustained vertical ascent at approximately $0.2$~m/s (Fig.~\ref{fig:dynamic}, right). This reveals a dynamic climbing regime in which successful locomotion does not require every instantaneous configuration to be statically stable.

\section{Discussion and Conclusion}

This work demonstrates that an elongated many-legged morphology can provide a simple and scalable foundation for climbing while largely preserving the mechanical architecture and low-dimensional control of terrestrial locomotion. Using passive microspine-equipped rotary limbs, the same platform achieves steep-surface climbing, horizontal-to-incline transitions, recovery from substantial attachment loss, and dynamically sustained vertical ascent. Across the morphology experiments, increasing segment number did not consistently increase climbing speed, but progressively expanded the range of slope angles over which locomotion could be sustained. Near the climbing limit, longer morphologies were also increasingly capable of surviving substantial attachment loss and re-establishing upward motion. Thus, the principal advantage of increased morphological redundancy appears not to be faster ascent under nominal conditions, but greater robustness as climbing difficulty increases. Although these experiments establish a clear advantage for longer many-legged morphologies, they cannot yet separate the effects of body length, contact number, and spatial contact distribution, since adding segments changes all three simultaneously. Future experiments combining selective limb activation with controlled variations in robot length could help isolate these contributions. 

The transition experiments similarly show that increasing segment number improves horizontal-to-steep transition capability. The longer body allows posterior limbs to remain supported and propulsive on the horizontal surface as anterior limbs establish attachment to the incline, while passive body deformation helps maintain additional contacts across both surfaces. Similar benefits of compliant body connections have been observed in many-legged terrestrial robots~\cite{ozkanaydin2020myriapod}. Separating the effects of geometric span and passive compliance will therefore be important for understanding the transition mechanism. 

The control experiments additionally show that morphology does not uniquely determine the climbing limit. Relatively small changes in gait timing can substantially alter locomotor performance, as previously observed for legged locomotion on complex substrates~\cite{li2010limbkinematics}. Specifically, the faster, lower-contact gait counterintuitively outperformed the slower, more contact-rich gait. Because these changes simultaneously affect both the number of engaged limbs and the velocity with which contacts are established and released, their individual contributions remain unresolved; future experiments will be needed to determine the relative importance of each mechanism. 

Finally, the qualitative vertical-climbing experiments show that static stability need not be maintained at every instant in a sufficiently dynamic climbing regime: continual renewal of attachment can sustain ascent through configurations that cannot independently support the robot. More quantitative characterization of this unexpected behavior will be important for determining the conditions under which such dynamically sustained climbing emerges and the mechanisms that enable it.

Together, these results suggest that climbing performance emerges from the coupled interaction among body and limb morphology, contact number and spatial distribution, limb and body compliance, and contact timing rather than from any single factor. Future work will focus on isolating these mechanisms experimentally, developing theoretical models that relate the observed morphology-dependent climbing, transition, and recovery behaviors to these underlying factors, and extending the platform beyond controlled laboratory substrates. Improving the limb--surface interface will be particularly important toward the latter objective. A systematic optimization of the fundamental limb-design parameters could improve the performance of the present interface, while compliant microspine arrays similar to those used in rotary systems such as DROP and Tbot~\cite{carpenter2016rotary,liu2015tbot} may enable more reliable engagement with asperity-rich engineered and natural surfaces. The modular architecture also provides an opportunity to vary limb design along the length of the robot rather than requiring identical contact mechanics at every segment. Biological climbing studies show that anterior limbs generate inward normal forces that counter gravitational pitch-back, whereas posterior limbs generate outward normal forces, while both contribute upward tangential forces~\cite{goldman2006cockroach}. This spatial variation suggests that anterior and posterior limbs may benefit from different mechanical designs. Although the single-DoF rotary architecture inherently couples surface-normal and tangential loading, appropriately tailored passive limb geometries could better accommodate these spatially varying force requirements while preserving the control simplicity and multimodal capabilities of the platform.

\section*{ACKNOWLEDGMENTS}

OpenAI's ChatGPT was used solely as a writing aid to refine the manuscript's grammar, clarity, concision, flow, and overall presentation across sections. All scientific ideas, hypotheses, experimental design, methods, data, analyses, interpretations, and conclusions were developed by the authors.


\bibliographystyle{IEEEtran}
\bibliography{bib}

\end{document}